%% file: main.tex
\documentclass[conference]{IEEEtran}
\IEEEoverridecommandlockouts
\usepackage{cite}
\usepackage{amsmath,amssymb,amsfonts}
\usepackage{algorithmic}
\usepackage{graphicx}
\usepackage{textcomp}
\usepackage{multirow,multicol}
\usepackage{enumitem}
\usepackage{xcolor}
\usepackage{dsfont}
\usepackage{hyperref}
\usepackage{booktabs,colortbl,tabularx}
\definecolor{SealOurs}{HTML}{EAF3F8}
\definecolor{SealAdapted}{HTML}{F5F1E7}
\def\BibTeX{{\rm B\kern-.05em{\sc i\kern-.025em b}\kern-.08em
    T\kern-.1667em\lower.7ex\hbox{E}\kern-.125emX}}
\begin{document}

\title{SealSense: Spatially Supervised Seal Text Recognition with Constrained Entity Correction
\thanks{This work has been submitted to the IEEE for possible publication. Copyright may be transferred without notice, after which this version may no longer be accessible.}}
\newcommand{\AuthorRowBreak}{%
  \and[\hfill\mbox{}\par\vspace{1.2em}\noindent\mbox{}\hfill]%
}

\author{%
\IEEEauthorblockN{Fanwei Zhu}
\IEEEauthorblockA{Hangzhou City University\\
Hangzhou, China\\
zhufw@hzcu.edu.cn}
\and
\IEEEauthorblockN{Chaosheng Zhu}
\IEEEauthorblockA{Alibaba Group\\
Hangzhou, China\\
zhuchaosheng.zcs@alibaba-inc.com}
\and
\IEEEauthorblockN{Junhao Ji}
\IEEEauthorblockA{Alibaba Group\\
Hangzhou, China\\
jijunhao.jjh@alibaba-inc.com}
\AuthorRowBreak
\IEEEauthorblockN{Zulong Chen}
\IEEEauthorblockA{Alibaba Group\\
Hangzhou, China\\
zulong.czl@alibaba-inc.com}
\and
\IEEEauthorblockN{Zhangfeng Huang}
\IEEEauthorblockA{Alibaba Group\\
Hangzhou, China\\
huangzhangfeng.hzf@alibaba-inc.com}
\and
\IEEEauthorblockN{Zhibo Yang}
\IEEEauthorblockA{\textit{Alibaba Cloud}\\
Hangzhou, China\\
zhibo.yzb@alibaba-inc.com}
\AuthorRowBreak
\IEEEauthorblockN{Zhao Li}
\IEEEauthorblockA{\textit{Zhejiang University}\\
Hangzhou, China\\
lzjoey@gmail.com}
\and
\IEEEauthorblockN{Hong Wen}
\IEEEauthorblockA{\textit{Independent Researcher}\\
Hangzhou, China\\
dreamonewh@gmail.com}
\and
\IEEEauthorblockN{Jianfeng Dong}
\IEEEauthorblockA{\textit{Zhejiang Gongshang University}\\
Hangzhou, China\\
dongjf24@gmail.com}%
}

\maketitle
\begin{abstract}
Enterprise document workflows often require exact recognition
of the organization names inscribed on seals. However,
irregular character layouts, degraded impressions, and
overlapping document content make reliable seal-title
recognition challenging. We present \textit{SealSense},
a geometry-aware system for accurate and efficient seal-title
recognition across heterogeneous seal appearances.
SealSense introduces a geometry-aware synthesis pipeline
that generates diverse training images with character-level
geometric annotations. These annotations provide explicit
spatial supervision for a lightweight Patch Attention
mechanism that emphasizes title-bearing regions without
requiring text localization or geometric rectification
at inference. To further resolve orientation and character
ambiguities, SealSense combines predictions across multiple
image orientations and exploits organization-name knowledge
through entity correction constrained by recognition
confidence, edit distance, and glyph similarity.
Extensive experiments on real-world and synthetic benchmarks
demonstrate that SealSense outperforms the strongest
baselines by at least 5 percentage points in exact-match
accuracy while reducing character error rates by over 50\%,
with an average recognition latency below 220\,ms per seal
image on both benchmarks. SealSense has been deployed on
Alibaba's intelligent business platform, where the
human-reported recognition error rate decreased from
15.25\% to 4.45\%, representing a relative reduction of
70.8\%.
\end{abstract}


\setcounter{dbltopnumber}{2}
\input{macro}
\input{sec-intro}
\input{sec-related}
\input{sec-approach}
\input{sec-expt}  
\input{sec-online}
\section{Conclusion}

In this paper, we presented \textit{SealSense}, a
geometry-aware seal-title recognition system designed
for industrial document processing.
By integrating geometry-aware synthetic data generation
with spatially supervised Patch Attention, SealSense
learns to emphasize irregularly arranged title characters
without explicit text localization or rectification
at inference.
Multi-orientation prediction and constrained entity
correction further improve recognition robustness
and exact-name accuracy.
Extensive experiments on real-world and synthetic
benchmarks demonstrate the superiority of SealSense
in recognition accuracy, robustness to diverse seal
appearances, and computational efficiency.
Its successful deployment on Alibaba's intelligent
business platform, with a 70.8\% relative reduction
in human-reported recognition errors, further
demonstrates its practical value in enterprise
document processing.

Despite these promising results, square seals remain
relatively challenging, motivating further investigation
into layout-aware character representation and reading
order modeling. Future work will also extend the
geometry-aware synthesis pipeline to accommodate
a broader range of seal types and layouts, and
improve the reliability of entity correction under
incomplete knowledge coverage.

\bibliographystyle{IEEEtran}
\bibliography{ref,baseline-references}
\end{document}

%% file: macro.tex
\newcommand{\eg}{\textit{e.g.}}
\newcommand{\xeg}{\textit{E.g.}}
\newcommand{\ie}{\textit{i.e.}}
\newcommand{\xie}{\textit{I.e.}}
\newcommand{\etc}{\textit{etc.}}
\newcommand{\etal}{\textit{et al.}}
\newcommand{\wrt}{w.r.t. }
\newcommand{\figref}[1]{Fig.~\ref{#1}}
\newcommand{\tableref}[1]{Table~\ref{#1}}
\newcommand{\sectref}[1]{Sect.~\ref{#1}}
\newcommand{\stitle}[1]{\noindent {\bf #1}}
\newcommand{\sstitle}[1]{\noindent {\emph{#1}}}
\newcommand{\ours}{\textit{SealSense} }

%% file: sec-intro.tex
\section{Introduction}

Seals are widely used in enterprise documents, including
contracts, invoices, financial records, and administrative
forms, to indicate organizational identity and authorization.
Automatically recognizing seal titles, \ie, the complete
organization names inscribed on seals, is essential for
document verification, information authentication, and
intelligent business processing. Unlike general text
extraction, these applications often require exact-name
recognition, where even a single incorrect character may
result in an incorrect organization identity. However,
seals frequently exhibit irregular character layouts,
degraded impressions, and substantial interference from
overlapping document content, making reliable recognition
particularly challenging.

Existing seal-title recognition methods typically rely
on text localization and geometric
normalization~\cite{huang2024seal,zhang2026seal},
which may limit their adaptability to diverse seal
structures and degraded impressions.
Although end-to-end sequence recognition has also
been explored~\cite{yu2023rest}, distinguishing sparse
title characters from complex visual interference
remains challenging.
Recent multimodal large language models (MLLMs)
offer greater flexibility in handling heterogeneous
seal appearances but remain susceptible to fine-grained
transcription errors.

\stitle{Challenges.}
Developing a reliable and efficient industrial seal-title
recognition system presents three challenges.
\begin{itemize}[leftmargin=*]
\item \textit{Insufficient training coverage of heterogeneous
seal appearances.} Real-world seals exhibit diverse geometric structures, including circular, elliptical, square, and double-ring layouts, with substantially different character
arrangements. Their appearances are further affected by fading, blur, occlusion, geometric distortion, and document reproduction artifacts. Collecting sufficient real samples to cover these variations is costly, particularly when fine-grained character-level annotations are required.
\item \textit{Spatial ambiguity between seal titles and
visual interference.}
Unlike conventional document text, seal-title characters
are often sparsely distributed along irregular paths,
interspersed with auxiliary inscriptions, decorative
patterns, and overlapping document content. Consequently,
the most visually prominent regions do not necessarily
correspond to the target title. Sequence recognizers
trained solely with transcription supervision receive
no explicit guidance on which visual regions contain
the target characters. Effectively identifying
title-bearing regions without introducing a separate
character localization or rectification pipeline
remains challenging.
\item \textit{Orientation and character ambiguity in
exact-name recognition.}
Seal titles may appear in arbitrary orientations,
while rare characters, visually similar glyphs, and
incomplete impressions introduce additional transcription
ambiguities. Reliable recognition therefore requires resolving
orientation uncertainty and exploiting domain knowledge
without overriding well-supported visual predictions.
\end{itemize}

\stitle{Our Approach.}
To address these challenges, we develop \textit{SealSense},
a geometry-aware and spatially supervised seal-title
recognition system comprising three complementary
components.

\textit{(1) Geometry-aware synthetic seal generation.}
Despite their diverse appearances, seal titles follow underlying geometric structures and character-placement rules. We exploit these properties to construct a multi-shape synthesis pipeline covering six representative seal types, incorporating realistic document backgrounds
and randomized visual degradations. As the rendering process automatically records character positions, sizes, and orientations alongside their transcriptions, the resulting synthetic data serve a dual purpose: expanding training coverage of heterogeneous seal appearances and providing fine-grained geometric supervision for recognition learning.

\textit{(2) Spatially supervised patch-aware recognition.}
To exploit the geometric annotations, we introduce a lightweight Patch Attention mechanism within a TrOCR-based recognition architecture. Character-level geometry is converted into patch-level spatial targets
that supervise a Mask Predictor to estimate the title relevance of visual patches. The predicted scores are used to adaptively reweight encoder features before decoding. By jointly optimizing sequence recognition and spatial prediction, the proposed mechanism
encourages title-relevant feature learning while preserving the flexibility of end-to-end sequence recognition and requiring no geometric annotations during inference.

\textit{(3) Orientation-aware decoding and constrained
entity correction.}
To further resolve recognition ambiguities, we combine beam-search decoding with rotation-based voting to exploit complementary predictions across image orientations. Uncertain transcriptions are subsequently refined using an organization-name knowledge base,
with corrections constrained by edit distance, recognition confidence, and glyph similarity. This design exploits external entity knowledge while mitigating the risk of inappropriate entity substitutions.

\stitle{Experimental Results and Industrial Impact.}
Extensive experiments on RealSeals, a real-world seal
collection, and SealBench, a controlled benchmark covering
six seal types and three difficulty levels, demonstrate
the effectiveness of \textit{SealSense}. It achieves exact-match
accuracies of 94.41\% and 93.52\%, outperforming the
strongest competing baselines by 5.00 and 5.37 percentage
points, respectively, while reducing character error
rates by over 50\% on both datasets. Its advantage is
particularly pronounced under challenging visual
conditions, achieving an accuracy improvement of
15 percentage points on the most difficult subset
of SealBench. Moreover, \ours processes each seal
image in less than 220\,ms on average on both datasets.
\ours has been deployed on Alibaba's intelligent business platform,
supporting a range of enterprise document-processing workflows and downstream applications, including contract verification, information authentication, and compliance review.
Following deployment, the human-reported recognition error rate decreased from 15.25\% to 4.45\%, representing a relative reduction of 70.82\%, demonstrating its practical value in improving the reliability of intelligent document processing.

We publicly release our code and the geometry-annotated synthetic dataset to facilitate reproducible research on seal-title recognition.~\footnote{\url{https://anonymous.4open.science/r/SealSense-7121/}}

\stitle{Contributions.}
Our main contributions are as follows:
\begin{itemize}[leftmargin=*]

    \item We develop a geometry-aware synthesis pipeline
    that generates diverse, realistic seal images with
    character-level geometric annotations for spatial
    supervision.

    \item We propose a spatially supervised recognition
    framework integrating lightweight Patch Attention,
    orientation-aware decoding, and constrained entity
    correction for accurate and efficient seal-title
    recognition.

    \item We construct SealBench for controlled robustness
    evaluation across seal types and difficulty levels,
    and demonstrate the effectiveness, efficiency, and
    industrial value of \ours\ through extensive experiments
    and real-world deployment.

\end{itemize}

%% file: sec-related.tex
\section{Related Work}
\label{sec:related_work}

\subsection{Seal Recognition}

Automatic seal recognition has attracted increasing
attention due to its importance in document verification
and enterprise information processing.
Yu et al.~\cite{yu2023rest} introduce the ICDAR 2023 Competition on Reading the Seal Title (ReST), which
has promoted research on seal-title detection and
recognition under irregular text layouts and complex
visual conditions. For example,
Huang et al.~\cite{huang2024seal} propose a two-stage
framework that combines an improved text detector
with a lightweight recognition network.
Zhang et al.~\cite{zhang2026seal} integrate color-based
background removal, orientation estimation, and polar
coordinate transformation to facilitate OCR of circular
seal text.
These approaches typically rely on explicit text
localization or geometric normalization, whose
effectiveness may vary across heterogeneous seal
layouts and degradation conditions.

Seal recognition is also related to seal authentication,
which focuses on verifying seal identity or detecting
forged impressions through visual similarity rather
than extracting textual content.
Lu et al.~\cite{lu2025seal} develop a multi-stage
Siamese network combining rotation correction and
similarity learning to match seal images against
reference templates.
Lai et al.~\cite{lai2026seal} propose a multi-level
feature-matching system for retrieving counterfeit
seal images from a forensic database.
Although effective for visual matching, these methods
do not directly extract organization names.

In contrast, our work focuses on exact organization-name
recognition across heterogeneous seal layouts and
complex document conditions.

\subsection{Scene Text Recognition and Multimodal OCR}

Seal-title recognition is closely related to scene
text recognition (STR), which addresses text recognition
under diverse visual conditions.
Early text spotting methods typically adopt separate
detection and recognition stages, while end-to-end
frameworks such as Mask TextSpotter~\cite{liao2019mask}
and ABCNet~\cite{liu2020abcnet} explicitly model
arbitrarily shaped or curved text.
Recent sequence-based recognizers, including
TrOCR~\cite{li2023trocr}, PARSeq~\cite{bautista2022parseq},
and ABINet~\cite{fang2021abinet}, further improve
recognition through Transformer architectures and
contextual language modeling.
Nevertheless, seal-title characters are often sparsely
distributed among decorative patterns, auxiliary
inscriptions, and overlapping document content.
Generic sequence recognizers without explicit spatial
supervision may struggle to distinguish title-bearing
regions from such interference.

More recently, multimodal large language models
(MLLMs)~\cite{deepmind2026gemini4argon,qwencloud2026,openai2023gpt4v} have demonstrated
strong capabilities in OCR and document understanding.
However, recent evaluations~\cite{liu2025ocrbench,fu2025ocrbenchv2}
reveal persistent limitations in recognizing uncommon
text and capturing fine-grained visual details.
These limitations are particularly consequential for
seal-title recognition, where even a single incorrect
character may result in an incorrect organization
identity. The inference costs of large models further
pose challenges for latency-sensitive industrial services.

Rather than relying on general-purpose multimodal
reasoning, \ours combines efficient, spatially supervised visual recognition with constrained entity correction to achieve reliable exact-name recognition.

%% file: sec-approach.tex
\section{Approach}
\subsection{System Overview}
In the document-processing pipeline, seal regions can be extracted using a YOLOv11-based detector. Since this work primarily focuses on seal title recognition, we formulate and evaluate the recognition task at the seal-image level.

Given a seal image $I\in\mathbb{R}^{H\times W\times 3}$, our objective is to recognize its title, i.e., the complete organization name associated with the seal, represented as a character sequence:
$Y=(y_1,y_2,\ldots,y_L)$, 
where $L$ denotes the sequence length and $y_i\in\mathcal{V}$ denotes a character from the recognition vocabulary. 
We formulate seal title recognition as an image-to-sequence learning task:
\begin{equation}
    \hat{Y}=\arg\max_Y P_\theta(Y\mid I)
\end{equation}
where $\theta$ denotes the parameters of the visual recognition model. 
\begin{figure*}[t]
\centering
\includegraphics[width=\textwidth]{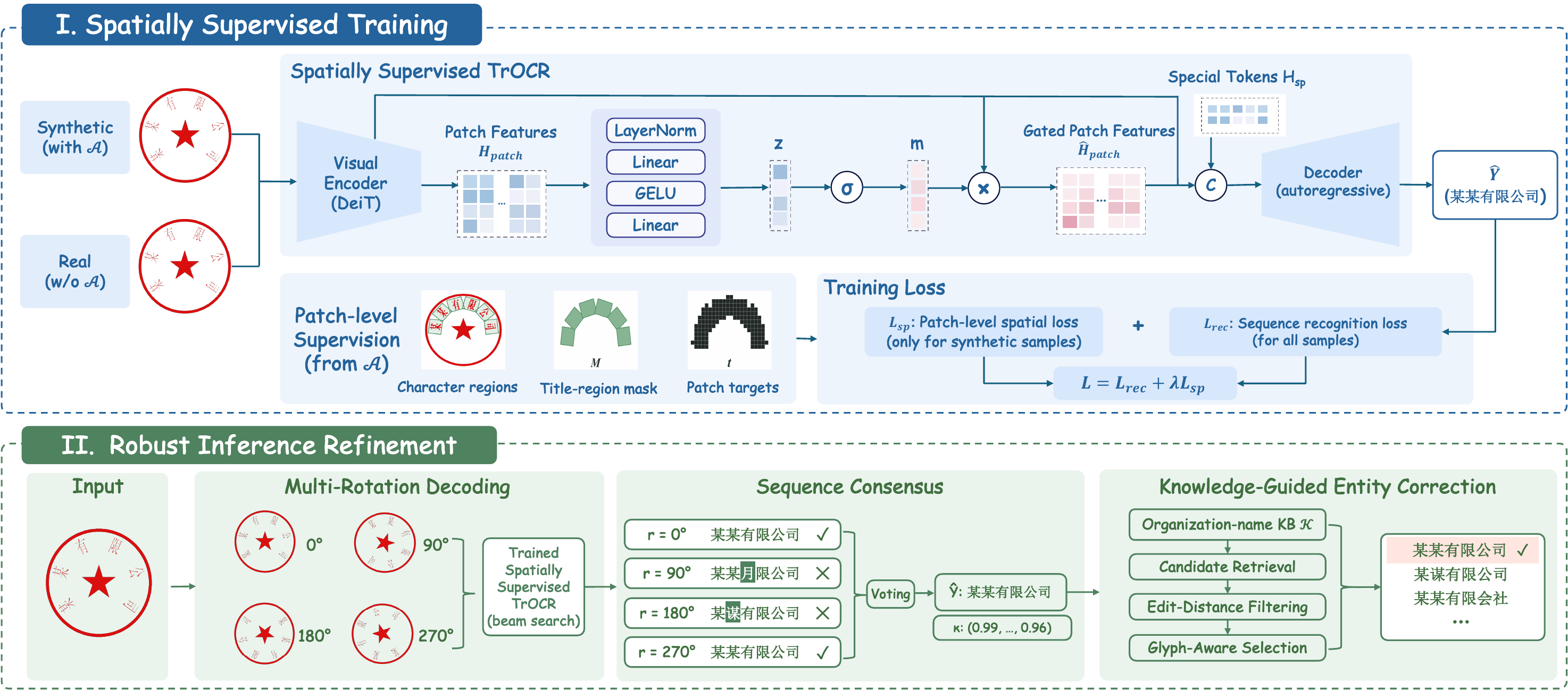}
\caption{\textbf{Overview of the SealSense framework.}
During training, geometry-aware synthetic seal generation
provides character-level geometric annotations for
spatially supervised patch-aware recognition.
During inference, the trained recognizer aggregates
predictions across multiple image orientations and
refines uncertain transcriptions through knowledge-guided
entity correction.}
\label{fig:framework}
\label{fig:sealsense-model}
\end{figure*}

As illustrated in Fig.~\ref{fig:sealsense-model}, our proposed recognition model \ours consists of three complementary components:
\begin{itemize}[leftmargin=*]
    \item Geometry-Aware Synthetic Seal Generation generates diverse seal images with realistic document backgrounds and degradations, while automatically recording character-level geometric annotations.
    \item Spatially Supervised Patch-Aware Recognition exploits these geometric annotations to guide visual feature learning through joint optimization of sequence recognition and patch-level spatial prediction.
    \item Orientation-Aware Decoding and Knowledge-Guided Correction aggregates recognition results from multiple image orientations and selectively corrects uncertain transcriptions using domain-specific organization-name knowledge.
\end{itemize}
The first two components are integrated during training, where synthetic images provide both transcription and spatial supervision, while real images contribute additional visual diversity and transcription supervision. During inference, the trained recognizer requires no geometric annotations and works
in conjunction with the third component to produce the final seal title.

\subsection{Geometry-Aware Synthetic Seal Generation}
\label{subsec:synthesis}

\begin{figure*}[t]
    \centering
    \includegraphics[width=\textwidth]{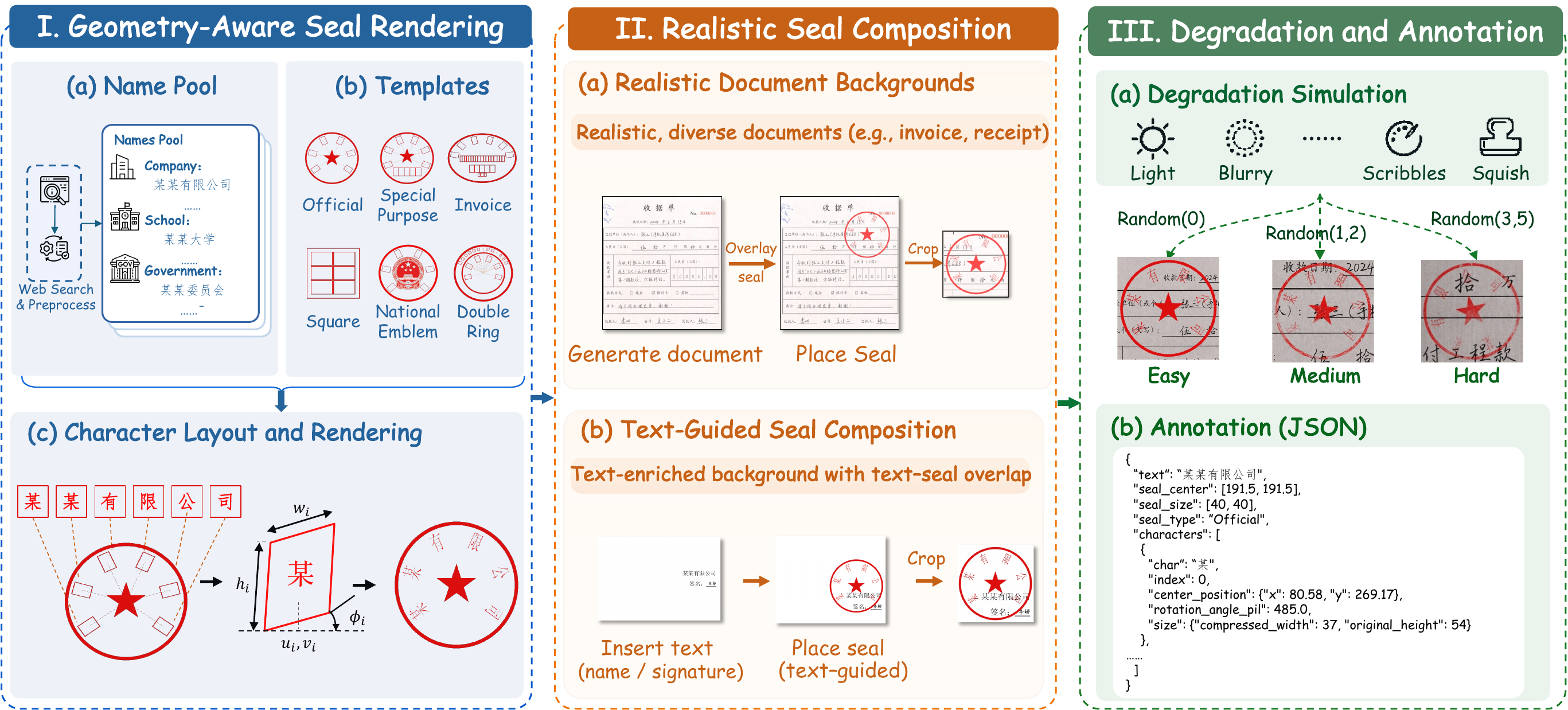}
        
    \caption{\textbf{Geometry-aware synthetic seal generation.} The pipeline integrates template-based seal rendering, realistic document composition, and difficulty-controlled degradation to generate diverse synthetic seal images with title transcriptions and character-level geometric annotations.}
    \label{fig:seal-synthesis}
\end{figure*}

Collecting sufficient real seal images to cover heterogeneous
seal layouts and document conditions is costly, particularly
when character-level geometric annotations are required.
To address this challenge, we develop a geometry-aware
synthesis pipeline that jointly generates seal images,
title transcriptions, and character-level annotations.
As illustrated in Fig.~\ref{fig:seal-synthesis}, the pipeline
consists of three stages: geometry-aware seal rendering,
realistic seal composition, and degradation simulation
and annotation.

\stitle{Geometry-Aware Seal Rendering.}
We collect organization names from web resources to
construct a name pool $\mathcal{N}$ covering diverse
title lengths and character combinations. To reproduce
heterogeneous seal appearances, we procedurally generate
six representative families of seal templates: official,
special-purpose, invoice, national-emblem, square, and
double-ring seals. Each template specifies the seal shape,
character layout, decorative elements, and auxiliary
inscriptions.

Given an organization name $Y=(y_1,\ldots,y_L)$ sampled
from $\mathcal{N}$ and a seal template, we determine the
position, size, and orientation of each title character
according to the geometric rules of the template.
The geometric attributes of character $y_i$ are defined as
\begin{equation}
    g_i=(\mathbf{c}_i,w_i,h_i,\phi_i),
    \label{eq:character_geometry}
\end{equation}
where $\mathbf{c}_i=(u_i,v_i)$ denotes the character
center, $w_i$ and $h_i$ denote its rendered width and
height before rotation, and $\phi_i$ denotes its
rotation angle.

For circular and elliptical layouts, character centers
are distributed along a template-specific arc:
\begin{equation}
    \begin{aligned}
        u_i &= u_0+a\cos\theta_i,\\
        v_i &= v_0+b\sin\theta_i,
    \end{aligned}
    \label{eq:elliptical_placement}
\end{equation}
where $(u_0,v_0)$ is the seal center, $a$ and $b$
are the horizontal and vertical radii of the character
placement ellipse, and $\theta_i$ denotes the angular
position of character $y_i$. Circular layouts correspond
to the special case $a=b$. Character sizes, angular
positions, and rotation angles are determined by the
title length, template geometry, and available rendering
space. Square seals follow predefined row or column
arrangements, while double-ring seals specify separate
concentric regions for title characters and auxiliary
inscriptions.

Based on the geometric attributes, the spatial region
of each title character is represented as a rotated
rectangle:
\begin{equation}
    P_i = \left\{
        \mathbf{c}_i + R(\phi_i)\mathbf{q}
        \mid \mathbf{q}\in Q_i
    \right\},
    \label{eq:character_region}
\end{equation}
where $Q_i=[-w_i/2,w_i/2]\times[-h_i/2,h_i/2]$
denotes the local rectangular character region centered
at the origin, and $R(\phi_i)$ is the two-dimensional
rotation matrix.

By recording these geometric attributes during rendering,
we can derive the spatial regions of individual title
characters without manual annotation.

\stitle{Realistic Seal Composition.}
Unlike cleanly rendered seals, real-world seal impressions
often overlap printed text, tables, signatures, and other
document elements, introducing substantial interference
to title recognition. To reproduce realistic stamping
conditions, we compose rendered seals with document
backgrounds using two complementary strategies.
\begin{itemize}[leftmargin=*]
    \item \emph{Realistic Document Backgrounds.}
To capture the diversity of document contexts encountered
in industrial scenarios, we employ GPT Image 2 to generate
realistic-looking business documents, such as invoices
and receipts, with diverse textual content and structural
layouts. Rendered seals are subsequently overlaid on
these documents to simulate seal impressions appearing
in different business contexts.
\item \emph{Text-Guided Backgrounds.}
To explicitly reproduce interference between seal
characters and underlying document text, we construct
document backgrounds by inserting organization names
sampled from $\mathcal{N}$ and corresponding signatures
rendered in different fonts onto blank paper.
Rendered seals are then deliberately placed over
these text regions to simulate text--seal overlap.
\end{itemize}

For both strategies, we crop the regions containing
the seals from the composed documents to obtain seal
images with realistic contextual backgrounds. The former
strategy provides diverse document contexts, while the
latter enables controlled simulation of textual
interference.

\stitle{Degradation Simulation and Annotation.}
Although the composed seal images reproduce realistic
document contexts, their visual appearance may still
differ from that of real-world seal impressions due to
variations in stamping quality, document conditions,
and acquisition processes. 
To further bridge this gap,
we introduce randomized degradation operations that
simulate three major sources of visual imperfections:
\begin{itemize}[leftmargin=*]
    \item \textit{Seal impression quality,} which includes ink variation, fading, and blur.
    \item \textit{Document condition,} which includes watermarks, scribbles, occlusion,
    and folds.
    \item \textit{Document capture and reproduction,} which includes low resolution,
    uneven lighting, glare, geometric distortion, and photocopy artifacts.
\end{itemize}

By applying 0, 1--2, or 3--5 randomly selected
degradation operations, we construct three difficulty
levels (Easy, Medium, and Hard) to simulate varying
degrees of visual degradation encountered in industrial
documents. 
Detailed configurations and representative examples are provided in Section~\ref{sec:experiments}.

Each generated image is accompanied by its title
transcription and character-level annotations
$\mathcal{A}=(a_1,\ldots,a_L)$, where
$a_i=(i,y_i,g_i)$ records the sequence index,
character identity, and geometric attributes of the
$i$-th character. 
Each synthetic sample is thus represented as
$(I,Y,\mathcal{A})$, where $I$ denotes the generated
seal image, $Y$ is its title transcription, and
$\mathcal{A}$ contains the corresponding character-level
annotations. These samples provide both transcription
supervision for sequence recognition and geometric
supervision for spatial learning, as described in
Section~\ref{subsec:recognition}.

\subsection{Spatially Supervised Patch-Aware Recognition}
\label{subsec:recognition}

To distinguish sparsely distributed title characters from
irrelevant visual content, we exploit the character-level
annotations generated in Section~\ref{subsec:synthesis}
and introduce a spatially supervised Patch Attention
mechanism into TrOCR~\cite{li2023trocr}. As illustrated
in Fig.~\ref{fig:sealsense-model}, the proposed mechanism
learns to estimate patch-level relevance to seal-title
recognition and modulates visual representations before
sequence decoding.

\stitle{Visual Encoding and Spatial Supervision.}
Following TrOCR, we resize and pad the input seal image
$I$ to a fixed resolution $H'\times W'$ while preserving
its aspect ratio. The preprocessed image is divided into
$N=H'W'/P^2$ non-overlapping patches of size $P\times P$.
A DeiT-based Transformer encoder~\cite{touvron2021deit}
processes these patches to obtain contextualized visual
representations:
\begin{equation}
    H=[H_{\mathrm{sp}};H_{\mathrm{patch}}],
\end{equation}
where $H_{\mathrm{sp}}$ contains the special tokens and
$H_{\mathrm{patch}}=[\mathbf{h}_1;\ldots;\mathbf{h}_N]
\in\mathbb{R}^{N\times d}$ contains the spatial patch
representations, with $d$ denoting the hidden dimension.

To provide explicit spatial supervision, we derive
character regions $\{P_i\}_{i=1}^{L}$ from the geometric
attributes recorded in the character-level annotation
$\mathcal{A}$ (Section~\ref{subsec:synthesis}).
These regions are mapped to the preprocessed image
coordinate system and rasterized to construct a binary
title-region mask $M$. Let $\Omega_j$ denote the pixel
region corresponding to the $j$-th image patch.
Its supervision target is defined as
\begin{equation}
    t_j =
    \mathds{1}\left[
        \sum_{(u,v)\in\Omega_j}M(u,v)>0
    \right],
    \label{eq:patch_target}
\end{equation}
where $\mathds{1}[\cdot]$ denotes the indicator function.
A patch is thus labeled positive if it overlaps any
title-character region, and negative otherwise.
The resulting binary targets
$\mathbf{t}=(t_1,\ldots,t_N)$ provide explicit spatial
guidance without requiring character-level segmentation
or patch-to-character alignment during recognition.

\stitle{Patch Attention Mechanism.}
To incorporate spatial guidance into sequence recognition,
we introduce a lightweight Mask Predictor $f_\psi$
at the output of the visual encoder. It consists of
a layer normalization layer, two linear layers, and
a GELU activation~\cite{ba2016layernorm,hendrycks2016gelu}.
For each spatial patch representation $\mathbf{h}_j$,
the predictor estimates its relevance to the title region:
\begin{equation}
    z_j=f_\psi(\mathbf{h}_j), \qquad
    p_j=\sigma(z_j),
    \label{eq:patch_prediction}
\end{equation}
where $\sigma(\cdot)$ denotes the sigmoid function.

Directly using $p_j$ to reweight patch representations
may excessively suppress visual information due to
imperfect spatial predictions, particularly for degraded
or partially occluded characters. We therefore introduce
a bounded soft gating mechanism:
\begin{equation}
    \begin{aligned}
        m_j &= m_0+(1-m_0)p_j,\\
        \tilde{\mathbf{h}}_j &= m_j\mathbf{h}_j,
    \end{aligned}
    \label{eq:patch_gate}
\end{equation}
where $m_0\in[0,1]$ specifies the minimum feature
retention ratio. By restricting the modulation weights
to $[m_0,1]$, the mechanism emphasizes title-bearing
patches relative to less relevant regions while
preserving potentially useful contextual information.

The modulated patch representations are concatenated
with the unchanged special tokens:
\begin{equation}
    \tilde{H}=
    [H_{\mathrm{sp}};
    \tilde{\mathbf{h}}_1;\ldots;
    \tilde{\mathbf{h}}_N].
    \label{eq:modulated_features}
\end{equation}
The TrOCR decoder then autoregressively generates the
seal title conditioned on $\tilde{H}$, retaining the
end-to-end recognition architecture without introducing
a separate character detection stage.

\stitle{Joint Recognition and Spatial Optimization.}
We jointly optimize sequence recognition and patch-level
spatial prediction. The recognition loss
$\mathcal{L}_{\mathrm{rec}}$ follows the standard
autoregressive cross-entropy objective of TrOCR,
while the spatial loss supervises the Mask Predictor
using the geometry-derived patch targets:
\begin{equation}
    \mathcal{L}_{\mathrm{sp}}
    =-\frac{1}{N}\sum_{j=1}^{N}
    \left[
        t_j\log p_j+(1-t_j)\log(1-p_j)
    \right].
    \label{eq:spatial_loss}
\end{equation}

The overall training objective is defined as
\begin{equation}
    \mathcal{L}=
    \mathcal{L}_{\mathrm{rec}}
    +\lambda\mathcal{L}_{\mathrm{sp}},
    \label{eq:joint_loss}
\end{equation}
where $\lambda$ controls the contribution of spatial
supervision. The spatial loss is applied only to samples with character-level geometric annotations, while real
images without such annotations are optimized using
$\mathcal{L}_{\mathrm{rec}}$ alone.

During inference, the learned Mask Predictor estimates
patch relevance directly from the encoded visual
representations, without requiring character-level
annotations or spatial supervision targets. The
lightweight predictor and feature modulation introduce
only a small additional computational cost to the
original recognition architecture.

\subsection{Robust Inference Refinement}
\label{subsec:refinement}

To further resolve recognition ambiguities arising from
arbitrary seal orientations and visually similar characters,
we introduce a two-stage inference refinement strategy
that combines multi-rotation decoding with constrained
knowledge-guided entity correction, as illustrated in
Fig.~\ref{fig:framework}.

\stitle{Multi-Rotation Decoding and Voting.}
To reduce orientation sensitivity without introducing
a separate orientation classifier, we employ rotation-based
test-time augmentation~\cite{shanmugam2021tta}.
Given a seal image $I$, we generate four views by
rotating it by $0^\circ$, $90^\circ$, $180^\circ$,
and $270^\circ$. Each view is independently processed by the trained
spatially supervised recognizer, with beam
search~\cite{freitag2017beam} used to obtain the
highest-scoring transcription for each view.

The resulting transcriptions are aggregated through
sequence-level voting, with the most frequently
predicted transcription selected as the consensus
result $\hat{Y}$. In the case of a tie, the transcription
with the highest length-normalized decoding score
among its supporting views is selected.

\stitle{Knowledge-Guided Entity Correction.}
To resolve remaining character ambiguities, we exploit
a domain-specific knowledge base $\mathcal{K}$
containing organization names. Given the consensus
transcription $\hat{Y}=(\hat{y}_1,\ldots,\hat{y}_{\hat{L}})$
and its associated character-level confidence scores
$\boldsymbol{\kappa}=(\kappa_1,\ldots,\kappa_{\hat{L}})$,
we perform selective correction through three steps.

\emph{(i) Confidence-Aware Candidate Retrieval.}
If $\hat{Y}$ exactly matches an entry in $\mathcal{K}$,
or all character confidence scores exceed a predefined
threshold, the prediction is returned unchanged.
Otherwise, candidate names are retrieved through length
filtering and character-bigram indexing for longer names.
The retrieved candidates are ranked by whole-name
textual similarity, retaining up to $K$ candidates
that satisfy a length-dependent similarity threshold.

\emph{(ii) Edit-Distance Filtering.}
To minimize unnecessary modifications to the original
prediction, we prioritize candidates with a Levenshtein
edit distance~\cite{levenshtein1966binary} of one,
corresponding to a single character insertion, deletion,
or substitution. Only when no eligible single-edit
candidate exists and the predicted title satisfies
a minimum length requirement do we consider equal-length
candidates with an edit distance of two. Each differing
position must exhibit either sufficiently low recognition
confidence or sufficiently high glyph similarity.

\emph{(iii) Glyph-Aware Ranking and Acceptance.}
Since textual similarity alone cannot distinguish
visually plausible substitutions, we incorporate glyph-level similarity based on Ideographic Description Sequences (IDS)~\cite{unicode17}, which encode the component structures and spatial relationships of Chinese characters.
The glyph similarity between two characters $a$ and $b$
is defined as
\begin{equation}
    s_g(a,b)=
    1-\frac{\mathrm{Lev}(d(a),d(b))}
    {\max\{|d(a)|,|d(b)|\}},
    \label{eq:glyph_similarity}
\end{equation}
where $d(\cdot)$ denotes the corresponding IDS
representation and $\mathrm{Lev}(\cdot,\cdot)$ denotes
the Levenshtein edit distance.

For an equal-length candidate
$C=(c_1,\ldots,c_{\hat{L}})$, we compute a
confidence-weighted glyph similarity score over
the differing positions
$\Delta=\{i:\hat{y}_i\neq c_i\}$:
\begin{equation}
    S_g(\hat{Y},C)=
    \frac{
        \sum_{i\in\Delta}w_i s_g(\hat{y}_i,c_i)
    }{
        \sum_{i\in\Delta}w_i
    },
    \label{eq:weighted_glyph_similarity}
\end{equation}
where $w_i=\max(1-\kappa_i,\epsilon)$, and $\epsilon$
is a small positive constant ensuring that every
differing position contributes to the score.
This weighting emphasizes characters with lower
recognition confidence. For candidates of different
lengths, we instead compute normalized edit similarity
between the concatenated IDS representations of
the two names.

Among eligible candidates with the same edit-distance
priority, we select the one with the highest glyph
similarity score. To prevent inappropriate entity
substitutions, an equal-length candidate is accepted
only if $s_g(\hat{y}_i,c_i)\geq\tau$ for every
$i\in\Delta$, where $\tau$ denotes the glyph
acceptance threshold. Candidates involving insertions
or deletions remain subject to the preceding retrieval
and edit-distance constraints.

If no eligible candidate is found or the selected
candidate fails the acceptance criterion, the original
prediction is retained. The knowledge base thus serves
as a complementary source of evidence rather than
a mandatory constraint on recognition outputs.

%% file: sec-expt.tex
\section{Experimental Evaluation}
\label{sec:experiments}
We conduct extensive experiments to evaluate the accuracy and latency of \textit{SealSense}, examine component contributions and sensitivity, and report observations from the production service.

\subsection{Experimental Settings}
\label{subsec:experimental_settings}
\subsubsection{Datasets}

We train \ours\ on approximately 370,000 synthetic
seal images generated using the pipeline described in
Section~\ref{subsec:synthesis} and 30,000 real seal images
collected from industrial documents. Synthetic samples
provide both title transcriptions and character-level
geometric annotations, whereas real samples provide
transcriptions only.

We evaluate recognition performance on two complementary
benchmarks:
\begin{itemize}[leftmargin=*, itemsep=0pt]
    \item \textbf{SealBench} contains 1,080 synthetic
    seal images generated using the same synthesis pipeline
    as the training data. It covers six representative
    seal types: official, special-purpose, invoice,
    national-emblem, square, and double-ring.
    These seal types exhibit diverse geometric layouts,
    including circular and elliptical arcs, compact
    character grids, and concentric text regions,
    introducing substantial variations in character
    positions, orientations, spacing, and reading order.

    \item \textbf{RealSeals} contains 1,162 seal images
    collected from industrial documents, capturing
    naturally occurring variations in seal layouts,
    stamping quality, and document conditions.
\end{itemize}

\begin{figure}[t]
    \centering
    \includegraphics[width=\columnwidth]
        {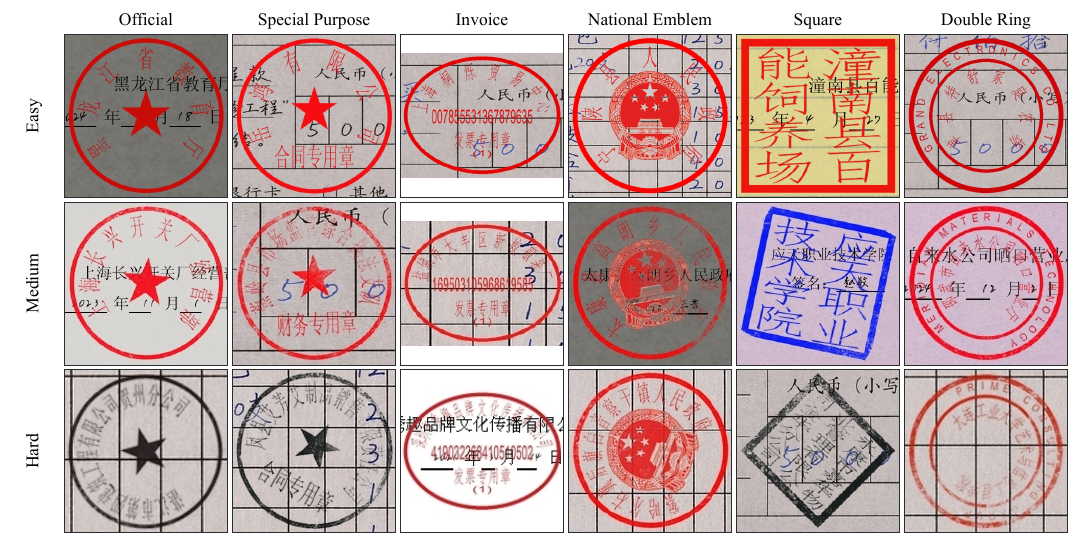}
    \caption{Representative SealBench samples across
    six seal types and three difficulty levels.}
    \label{fig:sealbench_examples}
\end{figure}

To systematically evaluate recognition robustness,
we organize SealBench into three subsets of increasing
difficulty, each containing 360 images evenly distributed
across the six seal types. Specifically, SealBench-E (Easy)
retains the original seal layouts and document backgrounds
without additional degradation; SealBench-M (Medium)
applies one to two randomly selected degradation operations
to simulate moderately challenging visual conditions;
and SealBench-H (Hard) applies three to five operations
to simulate scenarios where multiple sources of visual
interference coexist.
As summarized in Table~\ref{tab:difficulty_config},
harder subsets also feature wider rotation ranges,
longer titles, and lower image resolutions, thereby
capturing recognition challenges arising from multiple
factors. Fig.~\ref{fig:sealbench_examples} presents
representative samples across the six seal types and
three difficulty levels, illustrating the diversity of
geometric layouts, document backgrounds, and visual
degradation conditions.

The training and evaluation sets are disjoint at both
the image and organization-name levels, ensuring that
all evaluation images and organization names are unseen
during model training.

\begin{table}[htbp]
    \centering
    \caption{SealBench difficulty settings and sample characteristics.}
    \label{tab:difficulty_config}
    \footnotesize
    \setlength{\tabcolsep}{3pt}
    \renewcommand{\arraystretch}{1.05}
    \begin{tabular*}{\columnwidth}{
        @{\extracolsep{\fill}}lccc@{}
    }
        \toprule
        Configuration & Easy & Medium & Hard \\
        \midrule
        Degradation operations
            & 0 & 1--2 & 3--5 \\
        Global rotation
            & $0^\circ$
            & $0$--$15^\circ$
            & $0$--$90^\circ$ \\
        Mean title length (characters)
            & 7.0 & 11.2 & 15.4 \\
        Mean resolution (pixels)
            & $382{\times}369$
            & $231{\times}224$
            & $155{\times}149$ \\
        \bottomrule
    \end{tabular*}
\end{table}

\subsubsection{Baselines}
We compare \ours with four categories of competing
methods. 
\begin{itemize}[leftmargin=*]
    \item \textbf{OCR Systems.}
    We consider two representative OCR systems:
    Aliyun OCR API~\cite{aliyunocr} and PaddleOCR-VL-1.6~\cite{paddleocrvl16}.

    \item \textbf{General-purpose MLLMs.}
    We evaluate eight multimodal large language models:
    DeepSeek-v4-flash-vision-exp~\cite{deepseekv4vision},
    Claude-opus-5~\cite{claude5},
    GLM-5.3-flash~\cite{glm53},
    Kimi-k3.1-pro~\cite{kimik31},
    GPT-6-astra~\cite{gpt6},
    Qwen4-max~\cite{alibaba2026qwen4max},
    Gemini4-argon~\cite{deepmind2026gemini4argon}, and
    Qwen3.5-0.8B~\cite{qwen2026qwen35}.

    \item \textbf{Fine-tuned MLLMs.}
    To evaluate the effectiveness of task-specific
    adaptation, we fine-tune Qwen3.5-0.8B on the
    seal recognition task using the same real and synthetic training images as \textit{SealSense}, denoted as Qwen-0.8B-SFT.

    \item \textbf{Knowledge-enhanced Baselines.}
    To enable comparison under shared entity knowledge, we equip three competitive baselines with the proposed Entity Correction (EC) mechanism, denoted as Qwen4+EC, Gemini4+EC, and Qwen3.5-SFT+EC. To support confidence-aware correction, we explicitly prompt the MLLMs to output a confidence score for each recognized character alongside the transcription. These character-level confidence scores are used as inputs to the same EC mechanism as in \ours, with identical correction criteria and parameter settings.
\end{itemize}

\subsubsection{Evaluation Metrics}

In industrial applications such as organization identification and contract-party verification, an incorrect character may prevent successful entity matching. We therefore adopt \textit{exact-match accuracy (ACC)} as the primary metric, measuring the proportion of predicted titles that exactly match their references after whitespace and parenthesis normalization.

We quantify character-level transcription errors using \textit{Character error rate (CER)}, which is computed as the total Levenshtein edit distance~\cite{levenshtein1966binary}
between predicted and reference titles divided by
the total number of reference characters. Insertions can make CER exceed 100\%.

We also report \textit{inference latency}, measured
as the average processing time per seal image,
including preprocessing, decoding, and postprocessing.
For remotely accessed models, latency includes
communication and service overhead.

\subsubsection{Implementation Details}
We adopt TrOCR as the recognition backbone, with
$384\times384$ input images and $16\times16$ patches,
yielding 576 spatial tokens of dimension 384.
The model is trained using AdamW~\cite{loshchilov2019adamw}
for five epochs with a batch size of 16, an initial
learning rate of $5\times10^{-5}$ with cosine decay,
and a weight decay of 0.01.
Synthetic samples are optimized using the joint objective
in Eq.~\eqref{eq:joint_loss}, while real samples contribute
only to $\mathcal{L}_{\mathrm{rec}}$.
The minimum feature retention ratio $m_0$ and spatial
loss weight $\lambda$ are set to 0.9 and 0.3, respectively.

During inference, we use four rotation views ($0^\circ$, $90^\circ$,
$180^\circ$, and $270^\circ$), a beam width of 5, and a maximum decoding length of 128 tokens. For entity correction, we use an organization-name knowledge base constructed and frozen before evaluation,
without incorporating RealSeals reference transcriptions. We retrieve up to 10 candidates using a base textual
similarity threshold of 0.85. Two-edit corrections are restricted to titles of at least six characters, with a confidence threshold of 0.95 for candidate
filtering. The glyph acceptance threshold $\tau$
is set to 0.6.

\subsection{Overall Performance Comparison}
\label{sec:overall_performance}

\begin{table}[t]
    \centering
    \caption{Overall performance on RealSeals and SealBench.
    ACC and CER are in percentages. Time is in seconds per image. Best and second-best results are bolded
    and underlined, respectively.}
    \label{tab:main_comparison}
    \footnotesize
    \setlength{\tabcolsep}{2pt}
    \renewcommand{\arraystretch}{1.0}
    \begin{tabular*}{\columnwidth}{
        @{\extracolsep{\fill}}
        l ccc ccc @{}
    }
        \toprule
        \multirow{2}{*}{Method}
        & \multicolumn{3}{c}{RealSeals}
        & \multicolumn{3}{c}{SealBench} \\
        \cmidrule(lr){2-4}
        \cmidrule(lr){5-7}
        & ACC $\uparrow$ & CER $\downarrow$ & Time (s)
        & ACC $\uparrow$ & CER $\downarrow$ & Time  (s)\\
        \midrule

        \multicolumn{7}{l}{\textit{OCR Systems}} \\
        Aliyun OCR
        & 71.77 & 9.52 & 0.72
        & 37.31 & 28.92 & 0.93 \\
        PaddleOCR-VL-1.6
        & 67.73 & 13.74 & 0.71
        & 52.59 & 22.01 & 0.51 \\

        \midrule
        \multicolumn{7}{l}{\textit{General-purpose MLLMs}} \\
        DeepSeek-v4-flash
        & 39.93 & 23.87 & 4.69
        & 17.78 & 59.26 & 5.28 \\
        Claude-opus-5
        & 32.96 & 63.82 & 30.23
        & 19.35 & 135.24 & 19.41 \\
        GLM-5.3-flash
        & 42.25 & 23.85 & 22.10
        & 22.96 & 63.75 & 19.04 \\
        Kimi-k3.1-pro
        & 44.49 & 24.98 & 2.73
        & 27.13 & 239.03 & 2.63 \\
        GPT-6-astra
        & 41.31 & 23.27 & 16.87
        & 29.17 & 43.98 & 21.82 \\
        Qwen4-max
        & 79.95 & 4.63 & 2.20
        & 61.11 & 16.46 & 2.36 \\
        Gemini4-argon
        & 78.31 & 4.98 & 16.36
        & 72.59 & 11.10 & 14.95 \\
        Qwen3.5-0.8B
        & 18.42 & 86.23 & 0.62
        & 8.33 & 104.36 & 0.16 \\

        \midrule
        \multicolumn{7}{l}{\textit{Fine-tuned MLLMs}} \\
        Qwen-0.8B-SFT
        & 61.45 & 13.62 & \underline{0.33}
        & 81.67 & 5.12 & \textbf{0.09} \\

        \midrule
        \multicolumn{7}{l}{\textit{Knowledge-enhanced Baselines}} \\
        Qwen4-max+EC
        & 88.55 & 3.81 & 2.21
        & 68.70 & 15.95 & 2.39 \\
        Gemini4-argon+EC
        & \underline{89.41} & \underline{3.60} & 16.37
        & 78.98 & 10.54 & 14.97 \\
       {Qwen-0.8B-SFT+EC}
        & 75.13 & 12.41 & 0.36
        & \underline{88.15} & \underline{4.57}
        & \underline{0.12} \\

        \midrule
        \textbf{\ours}
        & \textbf{94.41}
        & \textbf{1.36}
        & \textbf{0.219}
        & \textbf{93.52}
        & \textbf{2.20}
        & 0.185 \\
        \bottomrule
    \end{tabular*}
\end{table}

\stitle{Recognition Effectiveness and Efficiency.}
As shown in Table~\ref{tab:main_comparison}, \ours\
achieves the highest ACC and lowest CER on both datasets, outperforming the strongest baselines by 5.00 and 5.37 percentage points in ACC and reducing CER by 62.22\% and 51.86\% on RealSeals and SealBench, respectively.
Most general-purpose OCR systems and MLLMs perform
considerably worse on SealBench than on RealSeals,
highlighting their limitations in handling diverse seal
layouts and visual degradations. Task-specific fine-tuning substantially improves Qwen3.5-0.8B, particularly on SealBench, but its accuracy remains below that of \ours.

In terms of efficiency, \ours\ processes each seal image
in 0.219 and 0.185 seconds on RealSeals and SealBench,
respectively. It achieves the lowest latency on RealSeals,
with a 74.7$\times$ speedup over the most accurate
baseline, Gemini4-argon+EC. Although the compact Qwen
models exhibit lower latency on SealBench, they achieve
lower recognition accuracy. 

\stitle{Comparison under Shared Entity Knowledge.}
Adding entity correction (EC) improves ACC for all three
evaluated baselines on both datasets, but its effect on CER varies. For example, on SealBench, EC raises Qwen4-max ACC from 61.11\% to 68.70\% while reducing CER from 16.46\% to 15.95\%. Entity correction resolves the remaining character errors in partially correct seal names, turning them into exact matches. 
\ours leads on both metrics even when the strongest
baselines have access to the same organization-name knowledge base.

\subsection{Robustness across Seal Appearances}
\label{sec:robustness}
We further evaluate the robustness of \ours across
heterogeneous seal layouts and varying recognition
difficulties, with results reported in
Tables~\ref{tab:seal_types} and
\ref{tab:difficulty_levels}, respectively.

\stitle{Robustness across Seal Types.}
Table~\ref{tab:seal_types} shows that \ours achieves the highest ACC and lowest CER on five
of the six seal types. Its advantage is particularly
pronounced on double-ring and square seals, outperforming the strongest baselines by 10.00 and 8.89 percentage points in ACC, while reducing CER by 66.99\% and 43.43\%, respectively. These results highlight the effectiveness of \ours in handling challenging layouts involving concentric text regions and grid-based character arrangements. Although Qwen3.5-SFT+EC performs better on national-emblem seals, \ours maintains consistently high recognition accuracy across heterogeneous seal geometries.
\begin{table*}[t]
\centering
\caption{Recognition performance across six seal types
on SealBench. ACC and CER are reported in percentages.}
\label{tab:seal_types}
\footnotesize
\setlength{\tabcolsep}{3pt}
\renewcommand{\arraystretch}{1.05}

\begin{tabular*}{\textwidth}{
@{\extracolsep{\fill}}lcccccccccccc@{}
}
\toprule
\multirow{2}{*}{Method}
& \multicolumn{2}{c}{Official}
& \multicolumn{2}{c}{Special-purpose}
& \multicolumn{2}{c}{Invoice}
& \multicolumn{2}{c}{National Emblem}
& \multicolumn{2}{c}{Square}
& \multicolumn{2}{c}{Double-ring} \\
\cmidrule(lr){2-3}
\cmidrule(lr){4-5}
\cmidrule(lr){6-7}
\cmidrule(lr){8-9}
\cmidrule(lr){10-11}
\cmidrule(lr){12-13}
& ACC$\uparrow$ & CER$\downarrow$
& ACC$\uparrow$ & CER$\downarrow$
& ACC$\uparrow$ & CER$\downarrow$
& ACC$\uparrow$ & CER$\downarrow$
& ACC$\uparrow$ & CER$\downarrow$
& ACC$\uparrow$ & CER$\downarrow$ \\
\midrule

\multicolumn{13}{l}{\textit{OCR Systems}} \\

Aliyun OCR
& 56.11 & 8.14
& 60.56 & 6.91
& 50.56 & 14.29
& 28.33 & 14.59
& 0.00 & 98.80
& 28.33 & 29.26 \\

PaddleOCR-VL
& 70.00 & 6.66
& 67.78 & 7.35
& 48.33 & 12.96
& 63.33 & 8.05
& 17.22 & 80.78
& 48.89 & 15.06 \\

\midrule
\multicolumn{13}{l}{\textit{General-purpose MLLMs}} \\

DeepSeek-v4-flash
& 17.78 & 58.90
& 22.22 & 50.98
& 20.00 & 46.71
& 4.44 & 73.13
& 25.56 & 63.59
& 16.67 & 64.73 \\

Claude-opus-5
& 22.22 & 197.48
& 20.00 & 53.97
& 23.89 & 54.77
& 3.33 & 213.68
& 34.44 & 114.91
& 12.22 & 181.05 \\

GLM-5.3-flash
& 26.11 & 61.37
& 25.00 & 56.67
& 21.11 & 47.29
& 10.56 & 76.27
& 36.11 & 65.22
& 18.89 & 74.35 \\

Kimi-k3.1-pro
& 34.44 & 42.48
& 31.11 & 43.82
& 27.22 & 38.42
& 12.78 & 67.25
& 33.33 & 51.03
& 23.89 & 1130.93 \\

GPT-6-astra
& 37.78 & 35.27
& 37.78 & 39.61
& 21.11 & 35.83
& 21.67 & 47.69
& 36.11 & 45.17
& 20.56 & 60.48 \\

Qwen4-max
& 72.22 & 7.55
& 72.78 & 8.24
& 58.33 & 12.90
& 69.44 & 8.15
& 41.67 & 39.87
& 52.22 & 21.40 \\

Gemini4-argon
& 75.00 & 4.54
& 78.89 & 6.32
& 65.00 & 10.07
& 76.11 & 5.63
& 70.56 & 31.65
& 70.00 & 7.87 \\

Qwen3.5-0.8B
& 17.22 & 56.09
& 2.78 & 107.75
& 11.67 & 96.50
& 2.22 & 73.49
& 13.33 & 81.72
& 2.78 & 209.77 \\

\midrule
\multicolumn{13}{l}{\textit{Fine-tuned MLLMs}} \\

Qwen-0.8B-SFT
& 85.00 & 2.91
& 85.56 & 2.25
& 76.67 & 3.69
& 91.67 & \underline{1.21}
& 72.22 & 16.11
& 78.89 & 4.25 \\

\midrule
\multicolumn{13}{l}{\textit{Knowledge-enhanced Baselines}} \\

Qwen4-max+EC
& 80.56 & 6.71
& 75.56 & 8.28
& 76.11 & 11.18
& 77.22 & 7.44
& 42.78 & 40.50
& 60.00 & 20.96 \\

Gemini4-argon+EC
& 81.67 & 3.85
& 82.78 & 5.98
& 80.56 & 8.49
& 80.00 & 5.33
& 70.56 & 31.75
& 78.33 & 7.33 \\

Qwen-0.8B-SFT+EC
& \underline{91.11} & \underline{2.17}
& \underline{88.89} & \underline{2.01}
& \underline{91.11} & \underline{2.40}
& \textbf{98.33} & \textbf{0.60}
& \underline{75.56} & \underline{15.82}
& \underline{83.89} & \underline{4.15} \\

\midrule

\textbf{\ours}
& \textbf{96.67} & \textbf{0.99}
& \textbf{95.56} & \textbf{1.23}
& \textbf{95.56} & \textbf{1.15}
& \underline{95.00} & 1.46
& \textbf{84.44} & \textbf{8.95}
& \textbf{93.89} & \textbf{1.37} \\

\bottomrule
\end{tabular*}
\end{table*}

\stitle{Robustness across Difficulty Levels.}
As shown in Table~\ref{tab:difficulty_levels}, although the fine-tuned Qwen3.5-0.8B variants achieve
slightly higher ACC on SealBench-E, the advantage of
\ours becomes increasingly pronounced at higher
difficulty levels. On SealBench-M and SealBench-H,
\ours achieves 94.44\% and 87.78\% ACC, outperforming
the strongest baselines by 2.22 and 15.00 percentage
points, respectively. From SealBench-E to SealBench-H,
the ACC of \ours decreases by only 10.55 percentage
points, compared with 26.66 for Qwen3.5-SFT+EC.
Meanwhile, its CER on SealBench-H remains at 3.85\%,
representing a 53.16\% reduction over the strongest
baseline.
These results highlight the robustness of \ours
under challenging visual conditions.
\begin{table}[t]
\centering
\caption{Recognition performance across three difficulty
levels on SealBench. ACC and CER are reported in
percentages.}
\label{tab:difficulty_levels}
\scriptsize
\setlength{\tabcolsep}{2pt}
\renewcommand{\arraystretch}{1.05}

\begin{tabular*}{\columnwidth}{
@{\extracolsep{\fill}}lcccccc@{}
}
\toprule
\multirow{2}{*}{Method}
& \multicolumn{2}{c}{SealBench-E}
& \multicolumn{2}{c}{SealBench-M}
& \multicolumn{2}{c}{SealBench-H} \\
\cmidrule(lr){2-3}
\cmidrule(lr){4-5}
\cmidrule(lr){6-7}
& ACC$\uparrow$ & CER$\downarrow$
& ACC$\uparrow$ & CER$\downarrow$
& ACC$\uparrow$ & CER$\downarrow$ \\
\midrule

\multicolumn{7}{l}{\textit{OCR Systems}} \\

Aliyun OCR
& 47.22 & 28.65
& 47.50 & 21.25
& 17.22 & 34.36 \\

PaddleOCR-VL
& 75.56 & 30.93
& 58.06 & 12.75
& 24.17 & 24.49 \\

\midrule
\multicolumn{7}{l}{\textit{General-purpose MLLMs}} \\

DeepSeek-v4-flash
& 27.22 & 52.98
& 22.78 & 47.73
& 3.33 & 70.07 \\

Claude-opus-5
& 32.22 & 233.95
& 23.89 & 131.94
& 1.94 & 93.67 \\

GLM-5.3-flash
& 40.56 & 48.12
& 26.94 & 50.39
& 1.39 & 79.99 \\

Kimi-k3.1-pro
& 32.22 & 970.88
& 39.44 & 30.94
& 9.72 & 58.42 \\

GPT-6-astra
& 50.28 & 23.47
& 30.83 & 30.97
& 6.39 & 62.15 \\

Qwen4-max
& 75.56 & 13.62
& 68.33 & 9.81
& 39.44 & 22.34 \\

Gemini4-argon
& 79.44 & 9.85
& 82.22 & 6.32
& 56.11 & 14.98 \\

Qwen3.5-0.8B
& 15.00 & 156.04
& 9.44 & 109.49
& 0.56 & 77.83 \\

\midrule
\multicolumn{7}{l}{\textit{Fine-tuned MLLMs}} \\

Qwen-0.8B-SFT
& \underline{99.17} & \underline{0.16}
& 86.67 & 2.51
& 59.17 & 9.14 \\

\midrule
\multicolumn{7}{l}{\textit{Knowledge-enhanced Baselines}} \\

Qwen4-max+EC
& 80.56 & 12.99
& 77.22 & 9.28
& 48.33 & 21.91 \\

Gemini4-argon+EC
& 84.72 & 9.14
& 86.11 & 6.02
& 66.11 & 14.30 \\

Qwen-0.8B-SFT+EC
& \textbf{99.44} & \textbf{0.12}
& \underline{92.22} & \underline{2.18}
& \underline{72.78} & \underline{8.22} \\

\midrule

\textbf{\ours}
& 98.33 & 0.59
& \textbf{94.44} & \textbf{1.91}
& \textbf{87.78} & \textbf{3.85} \\

\bottomrule
\end{tabular*}
\end{table}

\subsection{Effectiveness of Individual Components}
We evaluate the contributions of geometry-aware synthetic
data, spatially supervised recognition, and inference
refinement through overall and difficulty-wise ablation
studies, as summarized in Table~\ref{tab:ablation}.
For conciseness, we report only ACC, as the overall CER
results exhibit similar trends.

\begin{table}[t]
    \centering
    \caption{Overall and difficulty-wise ablation results
    of \ours\ in terms of ACC (\%).
    Bold indicates the full framework.}
    \label{tab:ablation}
    \footnotesize
    \setlength{\tabcolsep}{3pt}
    \renewcommand{\arraystretch}{1.05}
    \begin{tabular*}{\columnwidth}{
        @{\extracolsep{\fill}}lccccc@{}
    }
        \toprule
        \multirow{2}{*}{Variant}
        & \multirow{2}{*}{RealSeals}
        & \multicolumn{4}{c}{SealBench} \\
        \cmidrule(lr){3-6}
        & & Overall & E & M & H \\
        \midrule

        \textbf{\ours\ (Full)}
        & \textbf{94.41}
        & \textbf{93.52}
        & \textbf{98.33}
        & \textbf{94.44}
        & \textbf{87.78} \\

        \midrule
        \multicolumn{6}{l}{
            \textit{Geometry-Aware Synthetic Data}} \\

        w/o Synthetic Data
        & 88.30 & 82.04 & 94.17 & 82.22 & 69.72 \\

        \midrule
        \multicolumn{6}{l}{
            \textit{Spatially Supervised Recognition}} \\

        w/o Patch Attn.
        & 90.53 & 88.70 & 96.39 & 90.56 & 79.17 \\
        w/o Spatial Loss
        & 92.94 & 91.85 & 98.06 & 92.78 & 84.72 \\

        \midrule
        \multicolumn{6}{l}{
            \textit{Inference Refinement}} \\

        w/o Beam Search
        & 92.86 & 92.31 & 97.78 & 93.33 & 85.83 \\
        w/o Rot. Voting
        & 92.17 & 91.57 & 97.78 & 93.06 & 83.89 \\
        w/o Entity Corr.
        & 90.19 & 90.93 & 97.22 & 91.94 & 83.61 \\

        \bottomrule
    \end{tabular*}
\end{table}

\stitle{Effectiveness of Geometry-Aware Synthetic Data.}
Removing synthetic training data reduces ACC by 6.11
and 11.48 percentage points on RealSeals and SealBench,
respectively, yielding the largest performance drop among
all individual component removals. On SealBench, the reduction becomes increasingly pronounced with recognition difficulty, from 4.16 percentage points on Easy to 12.22 on Medium and 18.06 on Hard. These results show that adding synthetic data improves recognition on real seal images and yields the largest gains on the
most challenging synthetic subset.

\stitle{Effectiveness of Spatially Supervised Recognition.}
Removing Patch Attention, including both feature gating
and spatial supervision, reduces ACC by 3.88 and 4.82
percentage points on RealSeals and SealBench, respectively.
Retaining feature gating without spatial supervision
($\lambda=0$) partially recovers performance, while
introducing spatial supervision further improves ACC by
1.47 and 1.67 percentage points, respectively.
Notably, the ACC reduction caused by removing Patch
Attention increases from 1.94 to 8.61 percentage points
from SealBench-E to SealBench-H. On SealBench-H, feature
gating and spatial supervision contribute gains of 5.55
and 3.06 percentage points, respectively, highlighting
their complementary benefits under challenging visual
conditions.

\begin{figure}[t]
    \centering
    \includegraphics[width=\columnwidth]{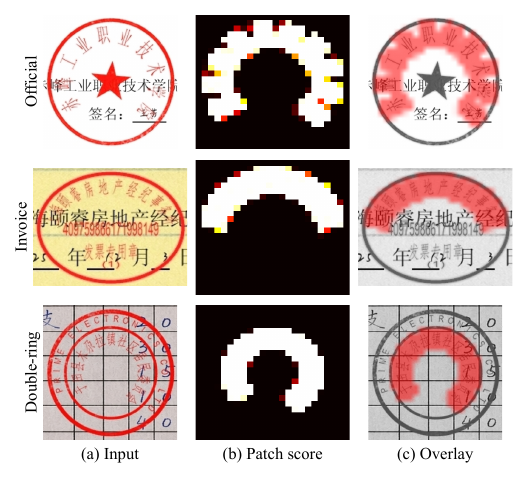}
    \caption{Visualization of learned patch-level spatial
    responses on SealBench-M. Brighter regions in the score
    maps and red regions in the overlays indicate higher
    predicted title-region scores.}
    \label{fig:spatial_response}
\end{figure}
Fig.~\ref{fig:spatial_response} further visualizes the
learned patch-level title-region scores across representative
seal types. High spatial responses follow title characters
along circular, elliptical, and concentric layouts, while
central emblems, numerical identifiers, and overlapping
document content generally receive lower responses.
These observations illustrate the spatial selectivity
learned by the proposed mechanism across heterogeneous
seal geometries.

\stitle{Effectiveness of Inference Refinement.}
Removing beam search, rotation-based voting, and entity
correction consistently reduces ACC on both datasets,
with reductions of 1.95, 3.89, and 4.17 percentage points
on SealBench-H, respectively. 
Entity correction provides the largest improvement
among the three refinement components, with its
contribution increasing from 1.11 percentage points
on SealBench-E to 4.17 percentage points on SealBench-H.
Rotation-based voting also becomes particularly
beneficial on challenging samples.
Notably, even without entity correction, \ours\ outperforms
all knowledge-enhanced baselines in overall ACC on both
datasets, demonstrating that its recognition advantage
is not solely attributable to external entity knowledge.

\subsection{Sensitivity to Model Configurations}
\label{sec:sensitivity}

We examine key training and inference configurations
of \ours\, focusing on spatial supervision, decoding
efficiency, and correction reliability. 

\begin{figure}[t]
    \centering
    \includegraphics[width=\columnwidth]{
        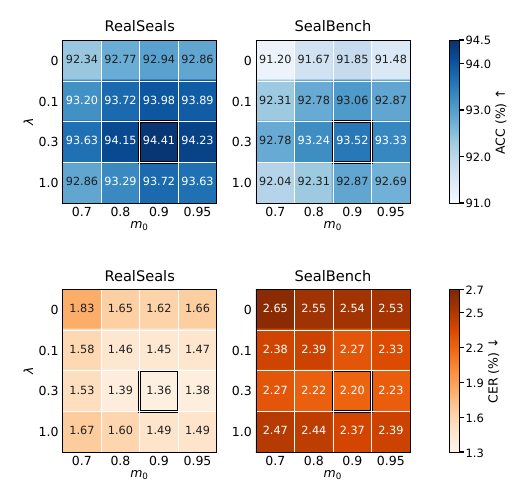}
    \caption{Sensitivity to the spatial loss weight
    $\lambda$ and minimum gating weight $m_0$ in terms
    of ACC (top) and CER (bottom). Outlined cells
    indicate the default configuration
    ($\lambda=0.3$, $m_0=0.9$).}
    \label{fig:spatial_sensitivity}
\end{figure}

\stitle{Sensitivity to Spatial Supervision Parameters.}
We jointly vary the spatial supervision weight
$\lambda\in\{0,0.1,0.3,1.0\}$ and the minimum gate
value $m_0\in\{0.7,0.8,0.9,0.95\}$.
As shown in Fig.~\ref{fig:spatial_sensitivity},
explicit spatial supervision ($\lambda>0$)
consistently improves ACC over feature reweighting
alone ($\lambda=0$). Performance peaks at
$\lambda=0.3$ across all evaluated gate configurations,
suggesting that excessive emphasis on the auxiliary
objective may compromise sequence recognition.

For $\lambda>0$, $m_0=0.9$ consistently yields
the highest ACC. A smaller $m_0$ may suppress
useful visual context, whereas a larger value
limits the effect of spatial reweighting.
The combination of $\lambda=0.3$ and $m_0=0.9$
achieves the highest ACC on both datasets and is
adopted as the default configuration.

\stitle{Accuracy--Efficiency Trade-off in Decoding.}
We independently vary the beam width and the number
of rotation views while keeping the remaining
configurations fixed. Table~\ref{tab:decoding_sensitivity}
shows that increasing the beam width from 1 to 5
improves ACC by 1.55 and 1.21 percentage points on
RealSeals and SealBench, respectively. Further
increasing the width to 8 provides no accuracy gain
but increases latency by over 33\% on both datasets.

A similar pattern is observed for rotation-based
voting. Increasing the number of views from 1 to 4
improves ACC by 2.24 and 1.95 percentage points,
respectively, whereas using eight views increases
latency by approximately 80\% without improving
recognition accuracy.

These results indicate diminishing returns from
expanding the decoding search space and rotation
coverage. We therefore adopt a beam width of 5
and four rotation views as a favorable
accuracy--efficiency trade-off.

\begin{table}[t]
    \centering
    \caption{Sensitivity to decoding configurations.
    ACC is reported in percentages and Time in
    milliseconds per image. Bold indicates the
    default configuration.}
    \label{tab:decoding_sensitivity}
    \footnotesize
    \setlength{\tabcolsep}{4pt}
    \renewcommand{\arraystretch}{1.0}
    \begin{tabular*}{\columnwidth}{
        @{\extracolsep{\fill}}l cc cc @{}
    }
        \toprule
        \multirow{2}{*}{Setting}
        & \multicolumn{2}{c}{RealSeals}
        & \multicolumn{2}{c}{SealBench} \\
        \cmidrule(lr){2-3}
        \cmidrule(lr){4-5}
        & ACC $\uparrow$ & Time (ms) & ACC $\uparrow$ & Time (ms)\\
        \midrule
        \multicolumn{5}{l}{\textit{Beam Width}} \\
        1 & 92.86 & 131 & 92.31 & 116 \\
        3 & 94.15 & 177 & 93.24 & 152 \\
        \textbf{5}
        & \textbf{94.41} & \textbf{219}
        & \textbf{93.52} & \textbf{185} \\
        8 & 94.32 & 292 & 93.43 & 248 \\
        \midrule
        \multicolumn{5}{l}{\textit{Number of Rotation Views}} \\
        1 & 92.17 & 71 & 91.57 & 65 \\
        2 & 93.55 & 120 & 92.78 & 102 \\
        \textbf{4}
        & \textbf{94.41} & \textbf{219}
        & \textbf{93.52} & \textbf{185} \\
        8 & 94.23 & 391 & 93.33 & 338 \\
        \bottomrule
    \end{tabular*}
\end{table}

\stitle{Reliability of Knowledge-Guided Correction.}
We investigate the impact of KB coverage and the
glyph acceptance threshold $\tau$ while keeping
the visual recognition outputs fixed.
In addition to ACC, we report correct corrections
(CC), where incorrect transcriptions become correct,
and incorrect corrections (IC), where the reverse occurs.

\begin{figure}[t]
    \centering
    \includegraphics[width=\columnwidth]{
        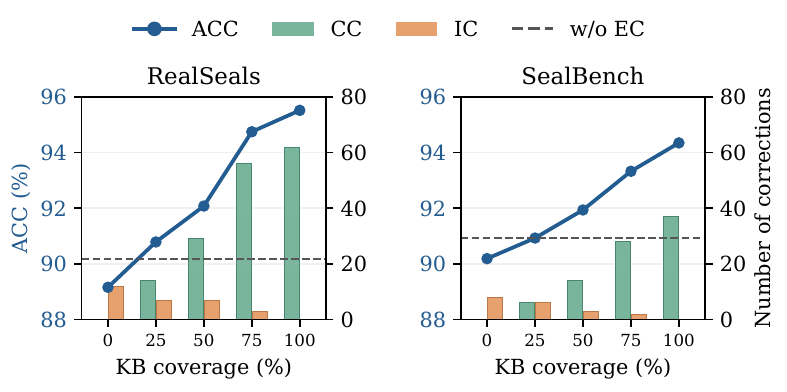}
    \caption{Impact of KB coverage on recognition accuracy
    and correction reliability. CC and IC denote correct
    and incorrect corrections, respectively.}
    \label{fig:kb_coverage}
\end{figure}

\sstitle{Impact of KB Coverage.}
Fig.~\ref{fig:kb_coverage} illustrates the impact of
knowledge availability on entity correction (EC).
As KB coverage increases, the number of correct
corrections (CC) generally increases, while incorrect
corrections (IC) decrease. Under zero coverage, EC
introduces incorrect substitutions without correcting
any recognition errors, resulting in lower ACC than
recognition without EC. Under complete coverage, ACC
reaches 95.52\% and 94.35\% on RealSeals and SealBench,
respectively, without introducing incorrect corrections.
These results highlight both the benefits of entity
knowledge and the potential risks of correction under
incomplete KB coverage.

\begin{figure}[t]
    \centering
    \includegraphics[width=\columnwidth]{
        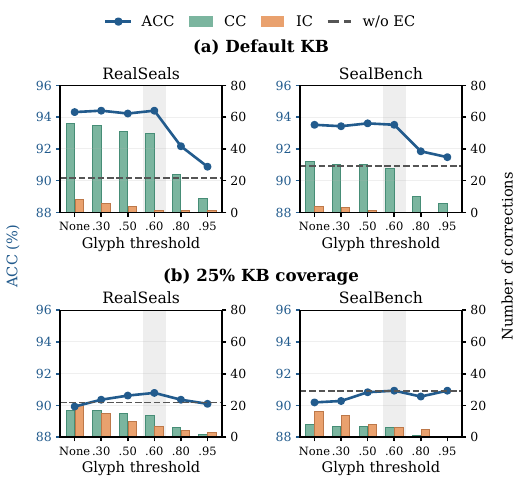}
    \caption{Impact of the glyph acceptance threshold
    under the default KB and 25\% KB coverage. Shaded regions indicate the selected
    threshold $\tau=0.6$.}
    \label{fig:glyph_threshold}
\end{figure}

\sstitle{Impact of Glyph Acceptance Threshold.}
Fig.~\ref{fig:glyph_threshold} examines the sensitivity
of EC to the glyph acceptance threshold $\tau$ under
the default KB and 25\% KB coverage.
Under the default KB, increasing $\tau$ from no final
glyph constraint to 0.6 reduces IC from 8 to 1 on
RealSeals and from 4 to 0 on SealBench, while retaining
most correct corrections.

The importance of glyph-level constraints becomes
more pronounced under limited KB coverage. Without
the final glyph constraint, EC introduces more incorrect
than correct corrections on both datasets.
Setting $\tau=0.6$ reduces IC by 65.0\% and 62.5\%
on RealSeals and SealBench, respectively, while retaining
82.4\% and 75.0\% of CC. However, excessively strict
thresholds also suppress correct corrections, limiting
the benefits of EC. These results support the selection
of $\tau=0.6$ as a favorable balance between correction
effectiveness and reliability under different levels
of knowledge availability.

%% file: sec-online.tex
\section{Industrial Deployment and Evaluation}
\label{sec:deployment}

Beyond offline benchmark evaluation, \ours\ has been
deployed as an online seal-title recognition service
on Alibaba's intelligent business platform, supporting
enterprise document processing across legal, financial,
and auditing scenarios. The recognized organization names
serve as structured information for downstream applications,
including information authentication, contract-party
verification, and legality review.

\subsection{Deployment Architecture}

\begin{figure}[t]
    \centering
    \includegraphics[width=\columnwidth]
        {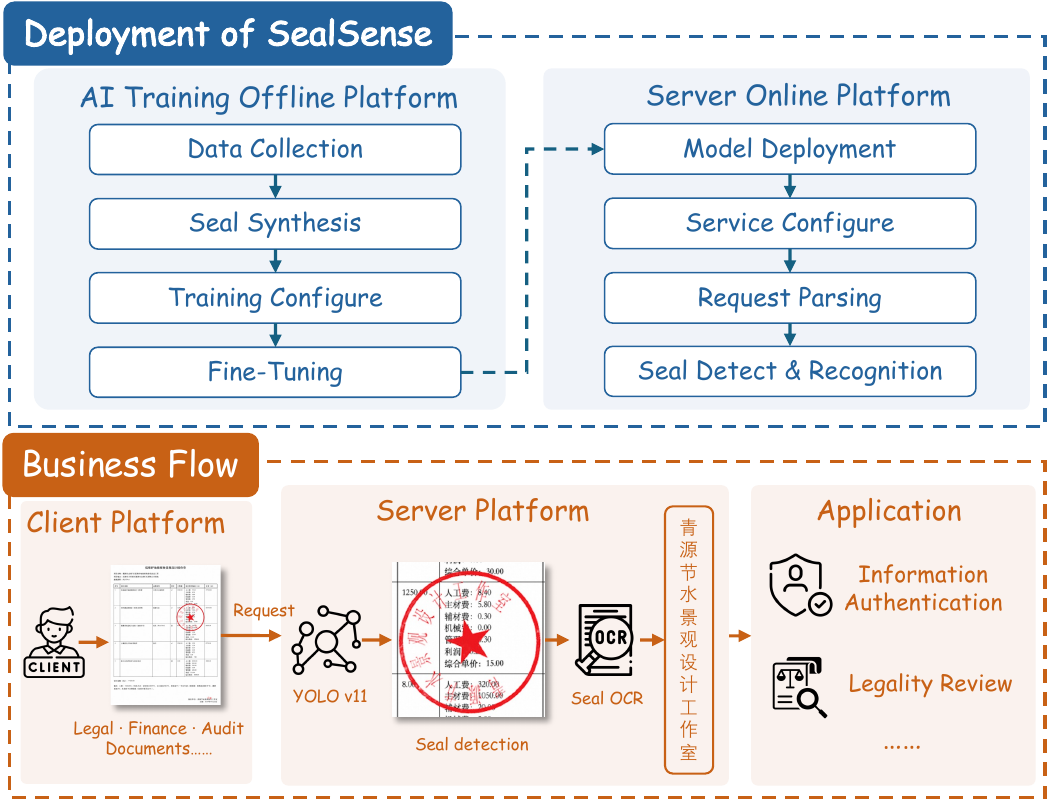}
    \caption{Industrial deployment architecture of \ours,
    comprising offline model training and online
    document-level seal recognition.}
    \label{fig:deployment}
\end{figure}

Fig.~\ref{fig:deployment} illustrates the deployment
architecture and business workflow of \ours, comprising
an offline AI training platform and an online recognition
service connecting client platforms with downstream
business applications.

\stitle{Offline Model Training.}
The offline AI training platform integrates data collection,
seal synthesis, training configuration, and model fine-tuning.
The geometry-aware synthesis pipeline is implemented on
MaxCompute to generate large-scale synthetic seal images
with character-level geometric annotations. These samples
are combined with real-world seal images to train the
spatially supervised recognizer, which is subsequently
deployed on the online server platform.

\stitle{Online Recognition Service.}
Client platforms submit document-level recognition requests
to the online server platform. Upon receiving a request,
the server parses the input document, employs YOLOv11 to
detect and extract seal regions, and applies \ours\ to
recognize the corresponding organization names.
The recognition results are returned as structured
information for downstream business applications.

\subsection{Industrial Evaluation}

Prior to the deployment of \ours, the production service
employed Qwen3.6-Plus for seal-title recognition.
We evaluate the industrial applicability of \ours
in terms of operational efficiency, recognition
effectiveness on previously reported failures, and
production-level impact.

\stitle{Operational Efficiency.}
Since deployment, the service has handled an average
of 854 document-level recognition requests per day,
with an average end-to-end latency of 855\,ms per
request. Unlike the seal-level recognition latency
reported in Section~\ref{sec:experiments}, this latency
covers the entire document-processing workflow, including
document parsing, seal detection, and title recognition,
with each document potentially containing multiple seals.
These observations demonstrate the feasibility of
integrating \ours\ into online document-processing
workflows.

\stitle{Recognition on Reported Failures.}
We collect 246 business documents, including contracts
and other legal documents, with recognition errors
reported under the previous system. These documents
contain 253 seals annotated with human-provided reference
titles. \ours\ achieves 94.9\% exact-match accuracy
on this collection, demonstrating its effectiveness
on challenging recognition cases encountered in
production.

\stitle{Production Impact.}
We compare human-reported recognition error rates over
three-month periods before and after deployment.
Following the deployment of \ours, the reported error
rate decreases from 15.25\% to 4.45\%, corresponding
to an absolute reduction of 10.80 percentage points
and a relative reduction of 70.82\%.
Together with its operational efficiency and recognition
effectiveness on previously reported failures, these
results demonstrate the practical value of \ours\
in improving the reliability of industrial document
processing.